\documentclass[sigconf, nonacm, 9pt]{acmart}

\renewcommand\footnotetextcopyrightpermission[1]{}

\AtBeginDocument{%
  }

\usepackage{multirow}
\usepackage{acro}
\usepackage{booktabs}
\usepackage{cleveref}
\usepackage{enumitem}
\usepackage[T1]{fontenc}
\usepackage{pgfplots}
\usepackage{pgfplotstable}
\usepackage{soul}
\usepackage{tcolorbox}
\usepackage{tikz}

\usetikzlibrary{
    arrows.meta,
    backgrounds,
    calc,
    positioning,
    shapes.geometric,
}
\usepgfplotslibrary{groupplots}
\pgfplotsset{compat=1.18}

\newcommand*\circled[1]{\tikz[baseline=(char.base)]{
            \node[shape=circle,fill,inner sep=1pt] (char) {\textcolor{white}{#1}};}}

\crefname{algorithm}{Alg.}{Algs.}
\crefname{equation}{Eq.}{Eqs.}
\crefname{figure}{Fig.}{Figs.}
\crefname{table}{Tab.}{Tabs.}
\Crefname{algorithm}{Algorithm}{Algorithms}
\Crefname{equation}{Equation}{Equations}
\Crefname{figure}{Figure}{Figures}
\Crefname{table}{Table}{Tables}

\newcommand{\kit}{\emph{Karlsruhe Institute of Technology}}
\newcommand{\upatras}{\emph{University of Patras}}
\newcommand{\ntua}{\emph{National Technical University of Athens}}

\DeclareAcronym{pe}{short=PE,long=processing element}
\DeclareAcronym{cnn}{short=CNN,long=convolutional neural network}
\DeclareAcronym{dnn}{short=DNN,long=deep neural network}
\DeclareAcronym{dse}{short=DSE,long=design space exploration}
\DeclareAcronym{edp}{short=EDP,long=energy-delay product}
\DeclareAcronym{hpa}{short=MPA,long=mixed-precision accelerator}
\DeclareAcronym{mac}{short=MAC,long=multiply-and-accumulate}
\DeclareAcronym{nn}{short=NN,long=neural network}
\DeclareAcronym{ppo}{short=PPO,long=proximal policy optimization}
\DeclareAcronym{ptq}{short=PTQ,long=post-training quantization}
\DeclareAcronym{rl}{short=RL,long=reinforcement learning}
\DeclareAcronym{qat}{short=QAT,long=quantization-aware training}
\DeclareAcronym{ucie}{short=UCIe,long=Universal Chiplet Interconnect Express}

\title{Energy-Efficient Inference of Multi-Model Workloads on Mixed-Precision Accelerator Systems}

\begin{document}

\author{
    Benedikt Dietrich\textsuperscript{a},
    Patrick Schmidt\textsuperscript{a},
    Konstantinos Balaskas\textsuperscript{b},
    Georgios Zervakis\textsuperscript{c},
    J\"urgen Becker\textsuperscript{a},
    J\"org Henkel\textsuperscript{a},
    Heba Khdr\textsuperscript{a}
}
\affiliation{
    \textsuperscript{a}\kit,
    \textsuperscript{b}\upatras,
    \textsuperscript{c}\ntua
    \country{}
}
\email{
    {benedikt.dietrich, patrick.schmidt2, becker, henkel, heba.khdr}@kit.edu,
    kompalas@ceid.upatras.gr,
    zervakis@mail.ntua.gr
}

\begin{abstract}
Heterogeneous multi-accelerator systems are a promising hardware platform for the concurrent execution of~\acp{dnn}.
They improve system utilization through accelerator-level parallelism and offer flexibility to address diverse network and layer characteristics with specialized logic.
This work focuses on a specific form of hardware heterogeneity: the precision of the multiply-accumulate units in each sub-accelerator.
Combined with mixed-precision quantization of the~\acsp{dnn}, such~\acp{hpa} have the potential for a substantial increase in energy efficiency, enabled by fine-grained navigation of the accuracy--energy--latency design space.
Although prior work has targeted multi-DNN inference on heterogeneous platforms, mixed-precision quantization remains an overlooked optimization dimension.
To this end, we present the first mixed-precision quantization and scheduling framework for multi-DNN workloads on~\acsp{hpa} that holistically considers layer properties and hardware capabilities, as well as the impact of scheduling decisions on the achievable accuracy of each~\acs{dnn}.
We evaluate our framework using established simulators and achieve an average (maximum) reduction of the energy-delay product of 26\% (52\%) compared to four state-of-the-art baselines across 25 workloads, two~\acs{hpa} designs, and two accuracy thresholds.
\end{abstract}

\maketitle
\pagestyle{plain}

\section{Introduction}
Multi-task and multi-modal workloads form the basis of many emerging applications that require a comprehensive understanding of the environment, such as in robotics, the Internet of Things~\cite{hou/2023/isca/multi_modal_aiot}, augmented/virtual reality~\cite{kim/2023/asplos/dream} or autonomous driving~\cite{sung/2022/rtas/level_4_ad}.
They often involve concurrent execution of multiple~\acfp{dnn}, each dedicated to processing different input sources (e.g., from different sensors) and/or fulfilling a certain task (e.g., object detection and classification).
Transitioning from single- to multi-DNN workloads increases the pressure on the underlying hardware, which is typically energy constrained in these embedded deployment scenarios.
Hardware architects have continuously sought to match the increasing demand for energy-efficient~\ac{dnn} inference through dedicated accelerators, e.g.~\cite{chen/2016/isca/eyeriss, jouppi/2017/isca/tpu} that exploit the inherent data-level parallelism in~\acp{dnn} through an array of~\ac{mac} units.
For multi-DNN workloads, heterogeneous multi-accelerator systems that natively support concurrent execution seem to become the dominant solution, as evidenced by the large number of research publications in recent years, e.g.,~\cite{kwon/2021/hpca/hetero_accel,jeong/2022/mobisys/band, kim/2023/asplos/dream, odema/2024/micro/scar}.
Chiplet technology facilitates the integration of independent, heterogeneous sub-accelerators connected through high-bandwidth, low-latency interconnects~\cite{onufryk/2025/micro/ucie} to a system of systems that improves over monolithic counterparts in terms of power density and heat generation, as well as, manufacturing cost and yield~\cite{odema/2024/micro/scar, naffziger/2021/isca/chiplet}.
Heterogeneity can stem from variations in micro-architectural implementation, memory hierarchy, computational precision, etc.
Therefore, these systems can be tailored to the diverse characteristics of different layers within a single~\ac{dnn} and across a multi-DNN workload.
Here, we focus on~\acfp{hpa} that support a different computational precision in each sub-accelerator~\cite{spantidi/2023/tetc/hda, balaskas/2024/esl/hetero_accel}.

Although (mixed-precision) quantization is one of the most widely used techniques to reduce the hardware footprint of~\ac{dnn} inference~\cite{gholami/2022/chapter/quantization}, it remains \emph{a largely unexploited optimization dimension} for multi-DNN inference.
\begin{figure}[t]
    \centering
    \includegraphics[width=\linewidth]{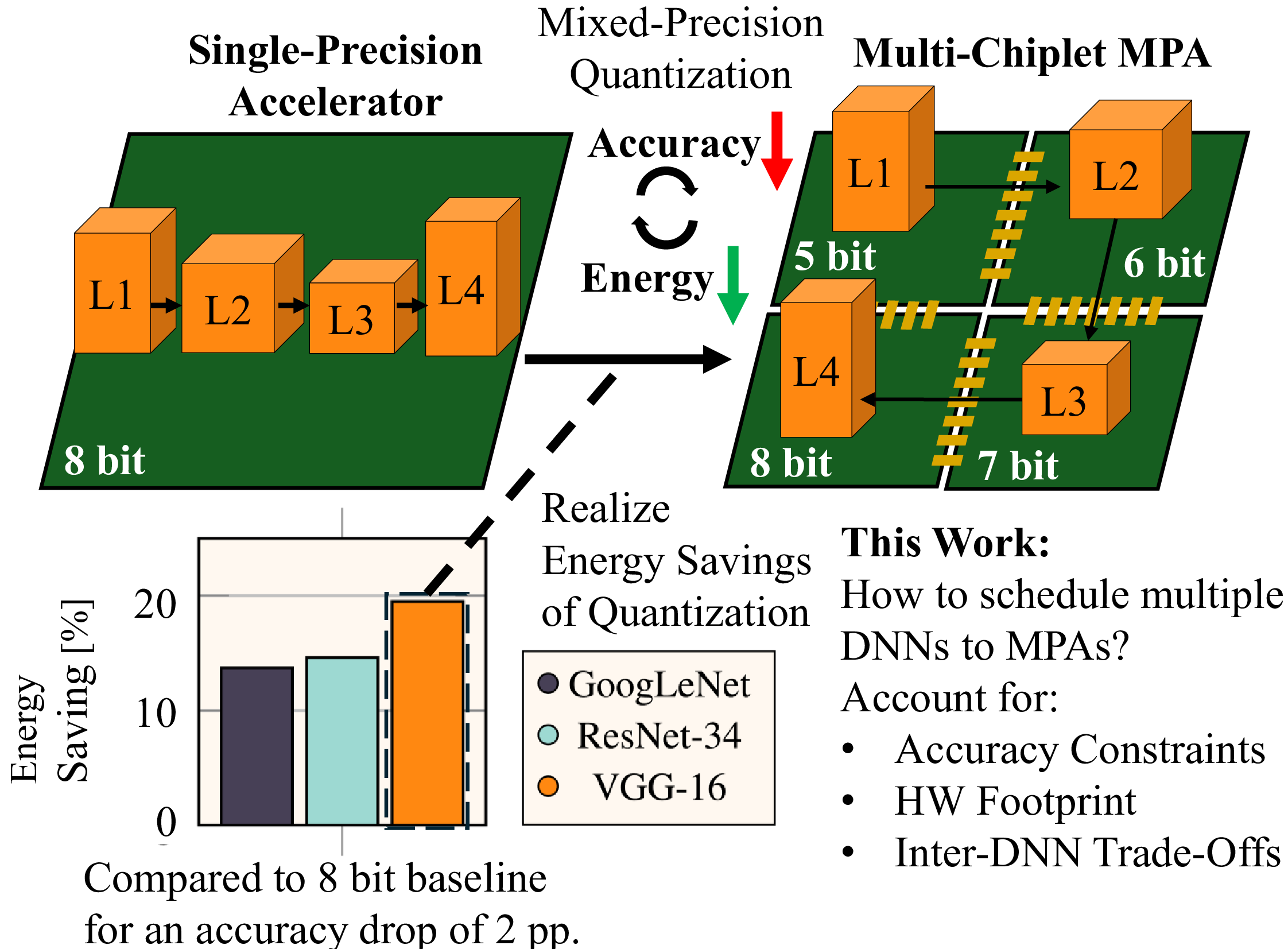}
    \def\captionText{The potential energy savings of mixed-precision quantization motivate considering it as a design optimization also for multi-model workloads.}
    \caption{\captionText}
    \Description{\captionText}
\label{fig:motivation}
\end{figure}    
This is due to the increased complexity of scheduling~\cite{verhelst/2022/sscm/ml_multicore}, which already involves a vast design space, exponential in the number of layers~\cite{odema/2024/micro/scar}, for multiple~\acp{dnn} on a heterogeneous platform.
Without precision heterogeneity, scheduling is exclusively about optimizing the hardware footprint of multi-DNN workloads, negotiating accelerator access according to the diverse layer characteristics of different~\acp{dnn}.
Taking precision heterogeneity into account, task performance becomes equally important, as scheduling decisions directly affect the achievable accuracy of each~\ac{dnn}. 

Only a few works have considered scheduling multi-DNN workloads to~\acp{hpa}. 
The work in~\cite{spantidi/2023/tetc/hda} tackled this problem by proposing a scheduling policy that assigns an entire \ac{dnn} to a sub-accelerator with a specific precision.
The work in~\cite{li/2025/iscas/fpga_quant_multi} follows a similar scheduling logic to~\cite{spantidi/2023/tetc/hda} but schedules individual layers of a~\ac{dnn} to sub-accelerators with different precisions.
Both~\cite{spantidi/2023/tetc/hda,li/2025/iscas/fpga_quant_multi} do not trade off sub-accelerator usage between different~\acp{dnn}.
They optimize the individual assignment of each \ac{dnn} (or layer), but do not perform a comprehensive optimization over the entire multi-\ac{dnn} workload. 
Moreover, they do not account for energy consumption in their scheduling decisions.
Consequently, \textit{these methods overlook a significant opportunity for optimization}.

In this work, we propose the first quantization and scheduling framework for multi-DNN workloads on~\acp{hpa} that \textit{jointly decides the execution order, accelerator assignment, and quantization of every layer while considering the characteristics of the entire multi-DNN workload, the underlying~\ac{hpa}, and an accuracy constraint for each~\ac{dnn}}.
This integration of mixed-precision quantization and layer-wise scheduling unlocks additional opportunities for improving energy efficiency (see~\cref{fig:motivation}).
Realizing these gains, however, requires addressing the following key \textbf{challenges}:
\begin{itemize}
    \item Scheduling on~\acp{hpa} involves a large number of possible layer-to-accelerator assignments, many of which violate the accuracy constraints of the individual models.
    The scheduler therefore needs to be made aware about what are the feasible solutions to enable efficient exploration.
    \item Even after excluding infeasible assignments, the scheduler must still jointly decide where and when to execute each layer, and negotiate accelerator access between concurrent models, evaluating the effects of its decisions on the total energy consumption and schedule makespan.
    These decisions are strongly coupled through resource contention and their long-term effect on the final schedule.
\end{itemize}

To address these challenges, our framework first performs a \textit{sensitivity analysis} that determines, for each~\ac{dnn}, the minimum required precision of every layer to maintain the target accuracy and, consequently, the subset of sub-accelerators on which the layer can execute safely.
This analysis defines the feasible design space from which the final schedule is constructed.
Complementarily, we devise \textit{a reinforcement-learning-based (RL-based) scheduling policy} that explores candidate schedules with the objective of minimizing the~\ac{edp} while respecting the accuracy constraints of the multi-\ac{dnn} workload.
We utilize~\ac{rl} for its adaptive learning capabilities that enable~\ac{dse} to progressively identify energy-efficient scheduling patterns and converge toward high-quality solutions.
In particular, we employ~\ac{ppo}~\cite{schulman/2017/corr/ppo} with action masking to enforce feasibility and reward shaping to improve learning efficiency by providing intermediate feedback during schedule construction.\\
Our work provides the following~\textbf{novel contributions}.
\begin{itemize}
    \item We propose the first integrated approach combining quantization and scheduling to optimize the energy efficiency of multi-DNN workloads on mixed-precision accelerators.
    \item We introduce a reinforcement-learning-driven scheduler to explore the vast design space involved, considering the hardware footprint and quantization sensitivities of all layers in the workload.
    \item Our framework substantially improves energy efficiency, outperforming the state of the art across various workloads under the same accuracy constraints.
\end{itemize}

\section{Related Work}
\label{sec:rw}
Heterogeneous multi-accelerator systems natively support concurrent execution of~\acp{dnn}, making them an ideal platform for multi-task and multi-modal workloads~\cite{sung/2022/rtas/level_4_ad, hou/2023/isca/multi_modal_aiot, kim/2023/asplos/dream}.
In addition, they combine different sub-accelerator designs providing hardware implementations tailored to the different characteristics of the workload~\cite{kwon/2021/hpca/hetero_accel}.
It takes smart scheduling solutions\footnote{In our work, we call scheduling the decision when and on which accelerator to run a specific layer of a~\ac{dnn}. This is in contrast to determining the optimal loop ordering and tiling for each layer, which is orthogonal to our work.} to harness this flexibility~\cite{verhelst/2022/sscm/ml_multicore}.
To this end, heuristics and hand-crafted algorithms~\cite{kwon/2021/hpca/hetero_accel, jeong/2022/mobisys/band, zhang/2022/dac/h2h, kim/2023/asplos/dream, odema/2024/micro/scar}, global and local optimization algorithms~\cite{dagli/2024/ppopp/hax_conn, zeng/2023/tc/multi_dnn_fpga} and~\acs{rl}~\cite{blanco/2024/dac/relmas, karatzas/2024/tetc/fairboost, karatzas/2024/date/rankmap} have been investigated by the literature. 
However, none of the above works considered quantization during optimization, be it during design time or at runtime.
Re-purposing them for \acp{hpa} scheduling requires discarding solutions found by the scheduler if they fail to meet the accuracy requirements of each model.
In an already vast combinatorial design space, this means that the scheduler would still spend effort exploring infeasible solutions.
In addition, this requires accuracy evaluation for every candidate solution produced by the scheduler.
Both aspects make exploration significantly more expensive, even impractical for common models and datasets~\cite{kress/2025/isqed/dig_analog}.

To our knowledge, only a few works considered the potential of quantization to reduce the hardware footprint of multi-DNN workloads~\cite{spantidi/2023/tetc/hda, cho/2023/corr/dynamix, balaskas/2024/esl/hetero_accel, li/2025/iscas/fpga_quant_multi}.
\acp{hpa} were first proposed in~\cite{spantidi/2023/tetc/hda} where multiple designs (sub-accelerator and precision combinations) were evaluated in an edge server setting.
Individual \acp{dnn} are quantized as a whole given an accuracy constraint and scheduling is done through a heuristic that chooses out of the feasible sub-accelerators (for which the accuracy can be maintained), the one with the shortest completion time.
The authors show that~\acp{hpa} can outperform homogeneous multi-accelerators that only use 8-bit precision for multi-DNN workloads within the same chip size.
In a similar vein, the work in~\cite{balaskas/2024/esl/hetero_accel} presents a design methodology to find the optimal multi-accelerator configuration for a given multi-DNN workload, tweaking both micro-architecural parameters and computational precision.
Both works assume uniform quantization and optimize the underlying hardware platform.
Instead, in our approach, we perform~\emph{scheduling at layer granularity with different layers of a~\ac{dnn} running at different precision}, unlocking further optimization potential and improving overall system utilization.
The work in~\cite{cho/2023/corr/dynamix}, proposes dynamic model adjustments (executing layers at floating point or int8 precision) depending on the number of~\acp{dnn} in a vision pipeline and a target frame rate or deadline constraint.
The authors do not target~\acp{hpa} with parallel accelerators and hence, do not consider optimization of the execution order of different layers in different~\acp{dnn}.
In~\cite{li/2025/iscas/fpga_quant_multi}, the authors use a heuristic similar to~\cite{spantidi/2023/tetc/hda} to schedule individual layers of a~\ac{dnn}.
The precision constraints are determined with mixed-precision~\ac{qat}.
Instead, we assume no opportunity or requirement for training/fine-tuning the quantized~\ac{dnn}.
(Re)training can be an effective means of reducing the accuracy drop of quantization, but it is impossible when the dataset is unavailable (e.g., for private or proprietary datasets).
In addition, the works~\cite{spantidi/2023/tetc/hda, li/2025/iscas/fpga_quant_multi} do not take energy into account when making a scheduling decision.
As a consequence, they do not trade off accelerator usage between the different~\acp{dnn} of the workload.

In summary, \emph{no state-of-the-art work provides comprehensive, energy-efficient scheduling for multi-DNN workloads on~\acp{hpa}}, thus leaving significant optimization potential untapped.

\section{RL-driven Scheduling of Multi-DNN Workloads on Chiplet-based MPAs}
\label{sec:technique}
\begin{figure}
    \centering
    \includegraphics[width=\linewidth]{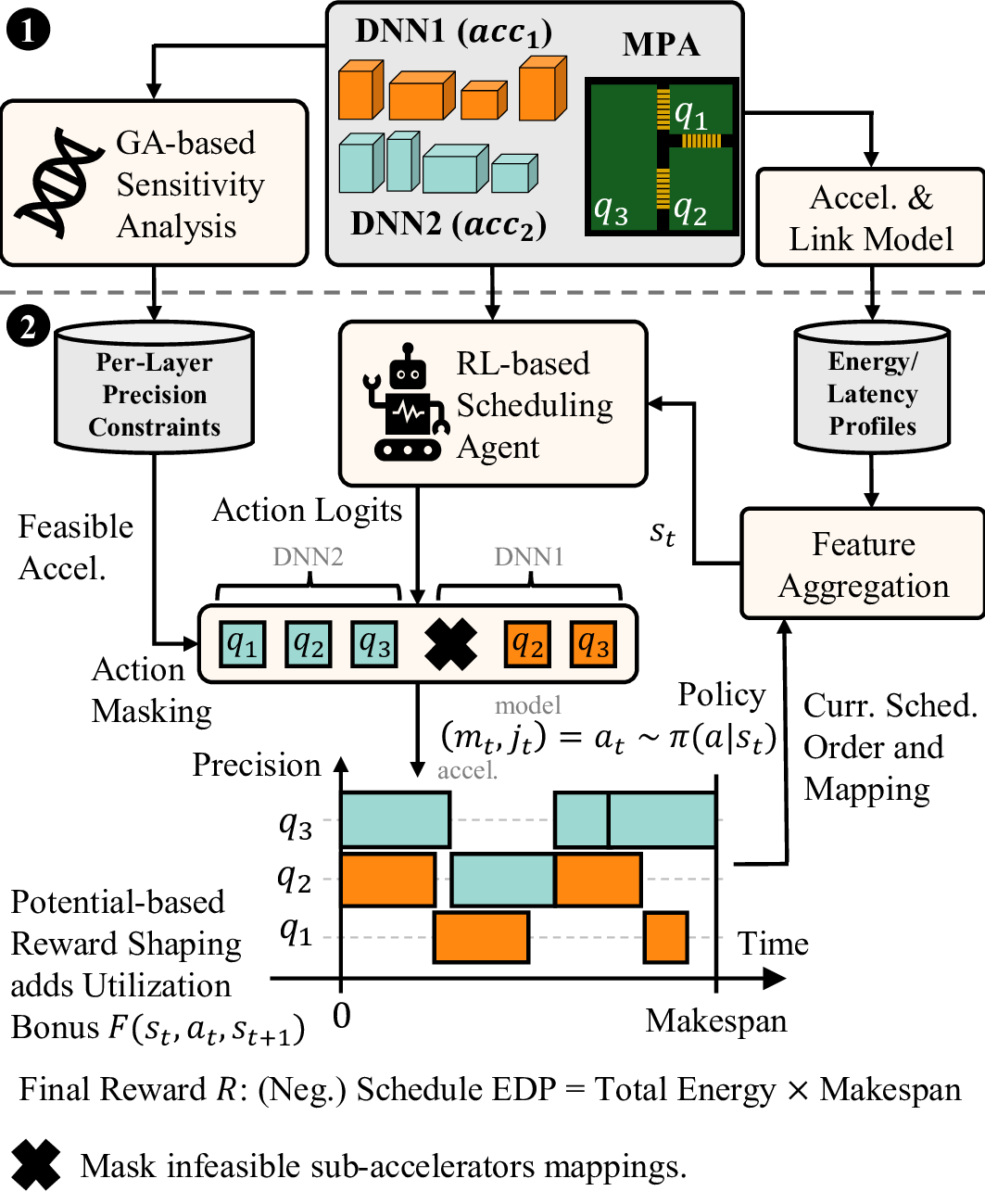}
    \def\captionText{Overview of our RL-driven scheduling and quantization framework, visualized for a 2-DNN workload and an MPA with three different precisions.
    }
    \caption{\captionText}
    \Description{\captionText
    }
    \label{fig:system}
\end{figure}

We present an automated scheduling framework for the energy-efficient execution of multi-DNN workloads on~\acp{hpa}.
We first formulate the problem by introducing the system model and target workload.
We then present our solution, which combines a genetic-algorithm-based sensitivity analysis with RL-based scheduling.
An overview of the framework is shown in~\cref{fig:system}, and~\Cref{tab:variables} summarizes the notation used throughout the paper.

\subsection{Problem Formulation}
\textbf{System Model:} We assume an established system architecture with $M$ sub-accelerators, each supporting a specific computational precision $q_m$~\cite{spantidi/2023/tetc/hda}.
Each sub-accelerator chiplet intergrates a grid of~\ac{mac} units, scratchpad memory and buffers for weights, activations and partial sums following the Eyeriss micro-architecture~\cite{chen/2016/isca/eyeriss} with row-stationary dataflow for low-power inference.
The sub-accelerator chiplets are connected to one another through a network-on-interposer. 
The target workload comprises a fixed set of $J$ \acp{dnn}, each with a target accuracy constraint $Acc_{crit,j}$.
We consider periodic or event-based invocation of this multi-DNN workload with a batch size of one.
Such a scenario is typical for embedded deployment, e.g., in the Internet of Things, autonomous driving, or robotics, to accomplish multiple different tasks (e.g., object detection, segmentation, and classification) or to process and/or fuse multiple data modalities for holistic perception of the environment.

\textbf{Objective:} Our goal is to find the most energy-efficient inference pipeline (layer quantization and scheduling) for a given workload; the one that minimizes the joint~\ac{edp}.
It is the product of the total energy consumption of all layers and the resulting makespan $C$ of the schedule.
The problem we are trying to solve is a variant of the flexible job-shop scheduling problem~\cite{brandimarte/1993/anor/fjssp}, which is known to be NP-hard~\cite{dauzere/2024/eor/fjssp}.
It involves a set of machines (sub-accelerators) $\mathcal{M}$ and jobs (\acp{dnn}) $\mathcal{J}$.
Each job is a series of operations (layers);
each operation can be executed on a subset of machines, and the execution of an operation on a specific machine incurs a runtime cost (latency + energy).
Let $L=\sum_j L_j$ denote the total number of layers in the workload.
Without considering accuracy constraints, each layer can be assigned to any of the $M$ sub-accelerators, yielding $M^L$ possible mappings.
In addition, layers of different networks can be interleaved in
$\frac{L!}{\prod_j L_j!}$ different ways.
Hence, the total number of possible schedules is $M^L \cdot \frac{L!}{\prod_j L_j!}$.
However, not all of these schedules are feasible, as some layer-to-accelerator assignments would violate the accuracy constraint of the corresponding~\ac{dnn}.
Therefore, the scheduler should only explore regions of the design space that maintain the accuracy constraint for every model of the workload.

\begin{table}[t]
    \footnotesize
    \centering
    \caption{System Parameters}
    \begin{tabular}{|c|l|}
        \hline
        \multicolumn{1}{|c|}{\textbf{Symbol}} & \multicolumn{1}{|c|}{\textbf{Description}} \\
        \hline
        $M$ & Number of Sub-Accelerators \\
        \hline
        $J$ & Number of Networks \\
        \hline
        $L$ & Total Number of Layers of the Workload\\
        \hline
        $L_j$ & Number of Layers of Model $j$\\
        \hline
        $l_t$ & Next Layer to be Scheduled for Network $j$ at Timestep $t$ \\
        \hline
        $Acc_{crit,j}$ & Accuracy Constraint for Network $j$ \\
        \hline
        $q_l$ & Min. Bit-width of Layer $l$\\
        \hline
        $q_m$ & Bit-width of Accelerator $m$\\
        \hline
        $s_t$ & Env. State (Partial Sched. Solution) at Timestep $t$ \\
        \hline
        $s_{j,i}$ & State Feature $i$ of Model $j$ \\
        \hline
        $a_t = (m_t, j_t)$ & \begin{tabular}{@{}l@{}}
             Agent Action (Next Network to Schedule from and\\
             Accelerator to Map it To) at Timestep $t$ 
        \end{tabular}\\
        \hline
        $\tau$ & Agent Trajectory (Final Sched. Solution) \\
        \hline
        $C(s_t)$ & Makespan of the (Partial) Schedule \\
        \hline
        $E_{l,m}$ & Exe. Energy Cons. of Layer $l$ on Sub-Accelerator $m$ \\
        \hline
        $T_{l,m}$ & Exe. Latency of Layer $l$ on Sub-Accelerator $m$ \\
        \hline
        $\Phi(s)$ & Reward-Shaping Potential Function \\
        \hline
    \end{tabular}
    \label{tab:variables}
\end{table}

\subsection{Our Proposed Solution}
Our novel framework addresses this problem in two complementary stages.
\circled{1} A preliminary sensitivity analysis identifies, for each layer, the minimum precision required to preserve the target accuracy of the associated~\ac{dnn}.
\circled{2} An RL-based scheduler explores the remaining, feasible design space to optimize the joint~\ac{edp}.

The sensitivity analysis prunes invalid candidate solutions even \emph{before} scheduling.
For each layer $l$ of the network $j$, it determines the minimum required precision $q_{j,l}$ such that the model accuracy remains above $Acc_{crit,j}$.
However, directly utilizing the layer-to-precision assignments as scheduling decisions for the multi-DNN workload could significantly impair the flexibility of the scheduler due to increased contention for the lower precision sub-accelerators.
Instead, we treat the findings of the sensitivity analysis as a lower bound for the scheduler~\cite{spantidi/2023/tetc/hda}: The initial sensitivity analysis translates the accuracy constraints per~\ac{dnn} into the set of feasible sub-accelerators for every layer
$ \mathcal{M}_{j,l} = \{m \in \mathcal{M} \mid q_m \ge q_{j,l}\}$.
As a result, the mapping space is reduced from $M^L$ to $\prod_{j,l} |\mathcal{M}_{j,l}|$.
This approach decouples accuracy evaluation from scheduling, since schedules can be evaluated without repeatedly running inference on validation data as long as all layer assignments remain within the feasible subsets.

\textbf{Algorithm Choices:} We use a genetic algorithm for the sensitivity analysis.
This choice is motivated by the strong interdependencies between the quantization of different layers, as the accuracy impact of quantizing one layer depends on the precision assignments of other layers~\cite{kress/2023/cn/cnnparted}.
With a genetic algorithm, we can perform a global search over the precision assignment for every layer, directly accounting for these layer interdepencies and their effect on the final accuracy.
For a model with $L_j$ layers, the search space already contains $M^{L_j}$ possible assignments.
This is a manageable search space for the preliminary analysis, whose goal is not to determine the final quantization, but to define the boundaries of the subsequent~\ac{dse}.
For the scheduling stage, we employ~\ac{rl}.
We consider~\ac{rl} particularly suitable for scheduling on~\acp{hpa}, as it can inherently be formulated as a sequential decision-making problem.
The scheduler constructs the solution step by step, and each decision influences future options through sub-accelerator access, contention, and layer depencies across the workload.
As a result, the quality of a scheduling action cannot be assessed in isolation, but only through its long-term contribution to the final~\ac{edp}.
Through temporal credit assignment, the scheduler identifies scheduling patterns beneficial to minimize~\ac{edp} through trial-and-error.
In addition, data-driven exploration of the large design space and continual learning from experience enable convergence toward high-quality solutions.
\subsection{DNN Profiling and Sensitivity Analysis}
Scheduling of the multi-DNN workload is preceded by layer-wise profiling and a sensitivity analysis for the individual~\acp{dnn} of the workload.
We rely on the TimeLoop~\cite{parashar/2019/ispass/timeloop} and Accelergy~\cite{wu/2019/iccad/accelergy} simulation and mapping toolchain to determine the latency and energy cost (originating from memory transfers and computation) for each layer in our workload on each sub-accelerator of our system.
In addition, we calculate the potential link costs (latency and energy) associated with a potential accelerator switch before each layer following the network-on-interposer link model of~\cite{kress/2023/cn/cnnparted}.

We use~\ac{ptq} starting from pre-trained networks to determine the minimum required precision for each layer.
The goal is not to find the most energy efficient quantization for each~\ac{dnn}, but to establish layer senstivities that allow maximum flexibility, when integrating multiple~\acp{dnn} into a joint schedule.
To derive the minimum precision required for each layer of a network, we employ a regular single-objective genetic algorithm with a nonlinear constraint~\cite{blank/2020/access/pymoo}.
An individual $\mathbf{q}$ in our genetic algorithm corresponds to a layer-to-precision assignment $q_l$ for each layer $l$ in the network.
Previous works have used weighted~\cite{pandey/2023/bmvc/mixed_prec_quant} and unweighted~\cite{kress/2025/isqed/dig_analog} aggregations of the precisions of the layers.
We use the objective function given by~\cref{eq:quant_obj_fn}.
\begin{equation}
    \min_{\mathbf{q}} \frac{1}{\sum_{l=0}^L T^{exe}_l} \sum_{l=0}^{L} q_l \cdot T^{exe}_{l} \text{ s.t. } Acc(\mathbf{q}) \ge Acc_{crit}
    \label{eq:quant_obj_fn}
\end{equation}
Here, $L$ is the number of layers in a~\ac{dnn}, $T^{exe}_l$ is the execution time of layer $l$.
This objective maximizes the time the~\ac{dnn} operates at low precision, allowing maximum flexibility for the scheduler.

By the end of the first stage, we have a look-up table with the minimum precision required for each layer to maintain each~\ac{dnn}'s accuracy constraint, the latency and energy consumption of every layer on every sub-accelerator of our system, and the link cost of an accelerator transition before every layer.

\subsection{Reinforcement-Learning-Based Scheduling}
The second step of our framework combines the individual~\acp{dnn} into a shared schedule while respecting the minimum precisions required to maintain the accuracy constraint.

\subsubsection{Environment Formulation}
We formulate the scheduling problem as an undiscounted episodic reinforcement learning problem~\cite{sutton/2018/book/rl}.
Scheduling is preceded by topological ordering to translate graph-based~\ac{dnn} representations into layer sequences~\cite{kress/2025/isqed/dig_analog}.
The scheduling agent keeps track of every layer of every~\ac{dnn} and decides in each step which layer to schedule next and to which sub-accelerator $m$ to map it.
Once a layer's execution finishes, its results are kept in DRAM until further processing.
Whenever a scheduling decision leads to an accelerator switch, the associated link cost is added to the latency and energy consumption of the layer.
If a layer has multiple inputs, we add the mean link cost for every predecessor that was executed on a different accelerator.
An episode ends once all layers of the multi-DNN workload have been scheduled.

\textbf{State Space:} The state of the environment $s_t$ corresponds to a partial solution of the scheduling problem in the optimization step $t$ and includes a summary of the characteristics of the already assigned layers, the next layers to schedule and the remaining layers.
The agent processes the state to decide which action to take next (for schedule generation) and to estimate the final~\ac{edp} starting from $s_t$ (for policy optimization). 
The state space includes $6 \cdot J$ features in total.
For each~\ac{dnn} $j$ in the workload, we use the following six features.
\begin{enumerate}[leftmargin=16pt]
    \item The sum of the latencies and the total energy consumption of the layers assigned before the optimization step $t$.
    Here, $l_t$ refers to the next layer to be scheduled for~\ac{dnn} $j$.
    \vspace{-3pt}
    \begin{align*}
        s_{j,1} = \sum_{l'=1}^{l_t - 1} T^{exe}_{l'}, \text{ } s_{j,2} = \sum_{l'=1}^{l_t - 1} E^{exe}_{l'}
    \end{align*}
    \vspace{-5pt}
    \item The average latency and energy (across feasible sub-accelerators) of the next layer to be scheduled $l_t$.
    Only accelerators $m$ with a bit-width $q_m$  greater than the minimum required bitwidth $q_{l_t}$ for the next layer $l_t$ are considered.
    \vspace{-3pt}
    \begin{align*}
        s_{j,3} &= mean(\{T^{exe}_{l_t}\}_{m, q_m\ge q_{l_t}})\\
        s_{j,4} &= mean(\{E^{exe}_{l_t}\}_{m, q_m\ge q_{l_t}})
    \end{align*}
    \vspace{-10pt}
    \item The sum of average latencies and energy consumption of the layers that remain to be scheduled after the next. Similarly, only feasible sub-accelerators are considered.
    \vspace{-3pt}
    \begin{align*}
        s_{j,5} &= \sum_{l'=l_t+1}^{L} mean(\{T^{exe}_{l'}\}_{m, q_m\ge q_{l'}})\\
        s_{j,6} &= \sum_{l'=l_t+1}^{L} mean(\{E^{exe}_{l'}\}_{m, q_m\ge q_{l'}})\\
    \end{align*}
    \vspace{-20pt}
\end{enumerate}
This type of feature aggregation provides a holistic overview of the scheduling problem without significantly expanding the feature space.
A compact representation of the scheduling problem allows us to use a fairly small~\ac{dnn} with two layers to represent the search policy.
This reduces the time to generate a single solution and allows exploration of more solutions within the same time, leading to a broader coverage of the design space.
The features of networks with no layers left to schedule are set to zero.

\textbf{Action Space:} Our agent jointly decides when and where to execute each layer.
In each step, it chooses the~\ac{dnn} $j$ the sub-accelerator $m$ to schedule next.
The action space is $\mathcal{M} \times \mathcal{J}$.

\textbf{Reward Function:} The reward function represents our objective of minimizing the joint~\ac{edp} of the workload.
It can only be determined once all layers have been scheduled, and therefore a non-zero reward is provided only in the final state.
For all other state transitions, the reward is zero.
The return of a trajectory $\tau$ (full episode of scheduling decisions) is given by~\cref{eq:return}.
\begin{equation}
    R(\tau) = - \frac{EDP(\tau)}{S}
    \label{eq:return}
\end{equation}
It corresponds to the negative~\ac{edp} of the schedule $\tau$ normalized by a constant scaling factor $S$.

\subsubsection{Scheduling Policy}
We use~\ac{ppo}~\cite{schulman/2017/corr/ppo} to implement the scheduling policy, alternating between schedule generation and policy optimization.
It builds on two neural networks, actor and critic.
The actor represents the control policy $\pi(a|s)$, a function that maps from states to a distribution over actions.
The critic evaluates the actions selected by the actor by providing an estimate of the policy's state value.
In our undiscounted episodic scheduling problem, the state value corresponds to the estimated (negative)~\ac{edp} achieved starting from a partial solution described by state $s_t$ using the current policy ($V(s_t) = \mathbb{E}\big[R(s_t)\big]$).
The policy $\pi$ is derived from the outputs of the actor network (one output neuron per action) using the softmax function.
We ensure that our scheduler adheres to the accelerator constraints established in the first stage by employing action masking~\cite{huang/2022/flairs/action_masking}, which sets the output value of infeasible actions (those that would lead to violation of the accuracy constraint) to a large negative number (see~\cref{eq:action_masking}).
\begin{align}
    (m_t,j_t) &= a_t \sim \pi(a|s_t) = softmax(mask(f_{act}(s_t)))\\
    mask(o) &= \begin{cases}o(m,j) & \text{if } q_m \ge q_{l_t}, l_t = nextlayer(j)\\-\infty & \text{otherwise}\end{cases}
    \label{eq:action_masking} 
\end{align}
Here, $o(m,l)$ is the output of the actor network $f_{act}$, corresponding to the accelerator $m$ and the network $j$.
\subsubsection{Reward Shaping}
Minimization of~\ac{edp} of the schedule corresponds to optimization of the reward function in~\cref{eq:return}.
It is a sparse reward function that only yields a non-zero value at the end of an episode because~\ac{edp} can only be determined once all layers have been scheduled~\cite{nasuta/2023/mod/reward_shaping_js}.
Sparse reward functions make it challenging for the agent to trace the implications of its actions on the final reward, especially for early actions in the episode~\cite{sutton/2018/book/rl}.
Therefore, we use potential-based reward shaping, which adds an auxiliary function $F(s_t, a, s_{t+1})$ to the original reward signal~\cite{ng/1999/icml/pbrs}.
The function is the potential difference $\Phi(s_{t+1}) - \Phi(s_{t})$ where $\Phi$ is called the potential function.
This formulation ensures that the \emph{optimal solution} for the altered problem formulation (with reward shaping) \emph{remains the same as the one of the original problem} (without reward shaping), an essential property to prevent unwanted side effects that could arise from hand-crafted reward functions that deviate from the original objective of minimizing the joint~\ac{edp}~\cite{amodei/2016/corr/reward_hacking}.
We applied a utilization-based potential function~\cite{nasuta/2023/mod/reward_shaping_js}, which we calculate as the fraction of the makespan $C(s_t)$ and the sum of the latencies for the layers already assigned in the partial schedule $s_t$ multiplied by the number of accelerators (see~\cref{eq:potential_util}).\\
\begin{equation}
    \Phi(s_t) = \frac{C(s_t)}{M \cdot \sum_{j} T^{exe}_{j}(s_t)}
    \label{eq:potential_util}
\end{equation}
Intuitively, this kind of reward shaping tells the agent to prioritize search within the region of the design space with high-utilization (partial) schedules - that these schedules bear greater potential of leading to low~\ac{edp} - but not sacrifice reductions in~\ac{edp} for increased utilization.
We measured a 17\%-decrease in~\ac{edp} for a four-DNN workload (comprising GoogLeNet~\cite{szegedy/2015/cvpr/googlenet}, ResNet-34 and -50~\cite{he/2016/cvpr/resnet}, and VGG-11~\cite{simonyan/2015/iclr/vgg}) compared to a solution found without reward shaping within the same number of steps.

\section{Evaluation}
In this section, we present the evaluation of our proposed scheduling framework.
We give details on the implementation and introduce the target workloads and~\ac{hpa} systems.
After providing an overview of the comparison, we provide insights on the learning behavior of the scheduler and the quality of the found solutions.
\subsection{Framework Implementation}
We evaluate our approach with established simulation tools~\cite{parashar/2019/ispass/timeloop, wu/2019/iccad/accelergy} that are widely used in the literature, e.g.,~\cite{blanco/2024/dac/relmas, kress/2023/cn/cnnparted}.
We relied on \texttt{stable-baselines}~\cite{raffin/2021/jmlr/stable-baselines3} to implement the RL-based scheduler and \texttt{pymoo}~\cite{blank/2020/access/pymoo} for the genetic algorithm used for sensitivity analysis.
We use a population size of 20 individuals and ran the genetic algorithm for 50 generations for every~\ac{dnn}.
The scheduler uses a two-layer neural network with 128 neurons per layer, shared between actor and critic.
The learning rate is set to 0.0003 and we do not change other hyper-parameters.
We use running estimates of mean and variance to normalize the state features~\cite{andrychowicz/2020/corr/onpolicy}.

\subsection{Mixed-Precision Accelerator Designs}
We explore two different chiplet combinations.
The first one comprises four different sub-accelerators with the precisions of eight, seven, six and five bits, abbreviated 8b-7b-6b-5b.
The second is a smaller system, 8b-6b, with two chiplets that support eight and six bits, respectively.
While even lower precisions may be possible for some~\acp{dnn} and layers, they do not merit an additional sub-accelerator because it would remain mostly underutilized.
That being said, our framework would also support lower precision accelerators if the target~\acp{dnn} allow for sub-5-Bit precision or in settings that allow fine-tuning or~\ac{qat}~\cite{gholami/2022/chapter/quantization}.
In both designs, each sub-accelerator is connected to all others through a UCIe interface~\cite{onufryk/2025/micro/ucie}.
\Cref{tab:system} provides an overview of the system's parameters.
\begin{table}
    \footnotesize
    \centering
    \caption{Parameterization of the multi-accelerator system using the Eyeriss micro-architecture~\cite{chen/2016/isca/eyeriss} and the network-on-interposer using the UCIe protocol~\cite{onufryk/2025/micro/ucie}.}
    \begin{tabular}{|l|c|}
        \hline
        \multicolumn{1}{|c|}{\textbf{Param.}} & \multicolumn{1}{|c|}{\textbf{Value}} \\
        \hline
        Precision & 8b-7b-6b-5b or 8b-6b \\
        \hline
        MAC Array & 14 $\times$ 14 \\
        \hline
        RF Size [B] & 384 (i), 6,144 (w), 512 (ps)\\
        \hline
        GB Size [kB] & 2,048\\
        \hline
        \end{tabular}
        \begin{tabular}{|l|c|}
        \hline
        \multicolumn{1}{|c|}{\textbf{Param.}} & \multicolumn{1}{|c|}{\textbf{Value}} \\
        \hline
        Data Rate [Gb/s] & 4 \\
        \hline
        Data Width [\#lanes] & 16 \\
        \hline
        Power efficiency [pJ/b] & 0.5 \\
        \hline
        Latency [ns] & 2 \\
        \hline
    \end{tabular}
    \label{tab:system}
\end{table}

\subsection{Multi-Model Workloads}
We consider seven different benchmark~\acp{cnn}:
GoogLeNet~\cite{szegedy/2015/cvpr/googlenet}, RegNetX-400MF~\cite{radosavovic/2020/cvpr/regnet}, ResNet-18, -34, and \mbox{-50~\cite{he/2016/cvpr/resnet}}, and VGG-11 and -16~\cite{simonyan/2015/iclr/vgg}.
All are pre-trained on the ImageNet dataset~\cite{russakovsky/2015/ijcv/imagenet}.
Typical applications involving the concurrent inference multiple~\acp{cnn} are autonomous driving~\cite{sung/2022/rtas/level_4_ad} and edge video analytics~\cite{yi/2020/mobicom/eagle_eye}. 
The accuracy constraints are determined by a drop of two or one percentage point from the accuracy achieved with uniform quantization to eight bits.
The quantization is calibrated and the accuracy constraint validated using the ImageNet validation dataset.
We use layer-wise linear symmetric quantization for both weights and activations.

We evaluate 25 different workload mixes: one with all seven~\acp{dnn} and eight mixes drawn at random with six, five and four~\acp{dnn} each.
We separate the workloads into those that include VGG-11 and -16 and those that do not.
VGG includes layers that have higher latency than the entire runtime of other~\acp{dnn}.
This allows us to evaluate our technique for mixes where computation is evenly spread across DNNs, and in highly-heterogeneous settings where a small number of~\acp{dnn} dominate the hardware footprint.

\begin{figure}
    \includegraphics[width=\linewidth]{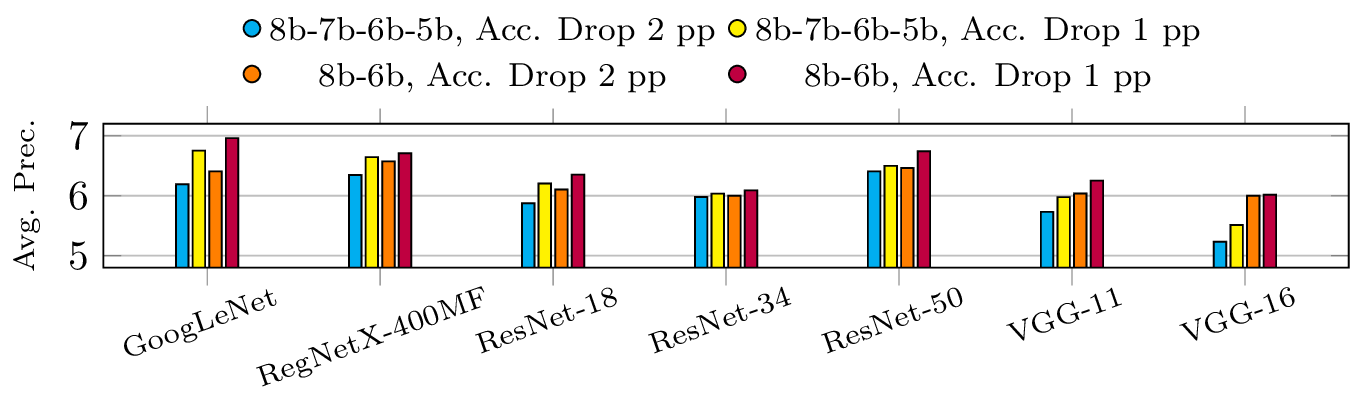}
    \caption{Avg. precision for the seven~\acp{dnn} in our benchmark set and four system configurations evaluated in this work.}
    \Description{Average precision for the seven~\acp{dnn} in our benchmark set and four system configurations evaluated in this work.}
    \label{fig:mixed_precision_quantization}
\end{figure}

\Cref{fig:mixed_precision_quantization} summarizes the quantization results for our sensitivity analysis used as a starting point for scheduling.

The combination of the precision configuration 8b-7b-6b-5b and an accepted accuracy drop of two percentage points (abbreviated \mbox{8b-7b-6b-5b/2pp}) provides the scheduler with maximum flexibility.
Imposing stricter accuracy requirements reduces this flexibility because more layers must be scheduled at higher precision, which increases contention.
Similarly, decreasing the number of sub-accelerators limits the scheduling possibilities.

\subsection{Comparison Baselines}
We compare our technique with four state-of-the-art techniques.

\textbf{\mbox{DNN-HS}}: The work in~\cite{spantidi/2023/tetc/hda} quantizes all layers of~\ac{dnn} to the same precision and schedules~\acp{dnn} one by one.
We call it \mbox{DNN-HS}, as it quantizes entire~\acp{dnn} and uses a scheduling heuristic.

\textbf{\mbox{Part-HS}}: This baseline combines mixed-precision quantization and~\ac{dnn} partitioning inspired by~\cite{kress/2023/cn/cnnparted}, with the heuristic scheduling logic from~\cite{spantidi/2023/tetc/hda} for every partition.
We generate partititons by grouping consecutive layers quantized to the same precision.
To decide from which~\ac{dnn} to schedule the next partition, we use a breadth-first approach~\cite{kwon/2021/hpca/hetero_accel}.

\textbf{\mbox{Layer-HS}}: We implement a baseline similar to~\cite{li/2025/iscas/fpga_quant_multi}.
As the work targets~\ac{qat}, we use the results of our sensivity analysis as input for the scheduler.
It assigns each layer individually accounting for the constraints determined by the sensitivity analysis.
The scheduling logic of~\cite{li/2025/iscas/fpga_quant_multi} follows a similar pattern to~\cite{spantidi/2023/tetc/hda}.
Here, too, we use a breadth-first approach to determine the layer order.

\textbf{FairBoost}: We choose FairBoost~\cite{karatzas/2024/tetc/fairboost} as a representative RL-based scheduler as it can be directly extended to mask infeasible accelerators (according to our sensitivity analysis) in order to make it accuracy aware.
It represents the scheduling problem as a tensor storing layer encodings and accelerator mappings, and uses a \ac{cnn}-based~\ac{rl} agent.
We use our profiling results as layer encodings and let the agent minimize the negative~\ac{edp}.
We set the support of the agent to match this reward.

For DNN-, Part- and Layer-HS the scheduling result depends on the order in which~\acp{dnn} are processed.
Hence, we exhaustively search all permutations of the workload mix and use the best result.
\subsection{Evaluation Results}
\begin{figure}
    \includegraphics[width=\linewidth]{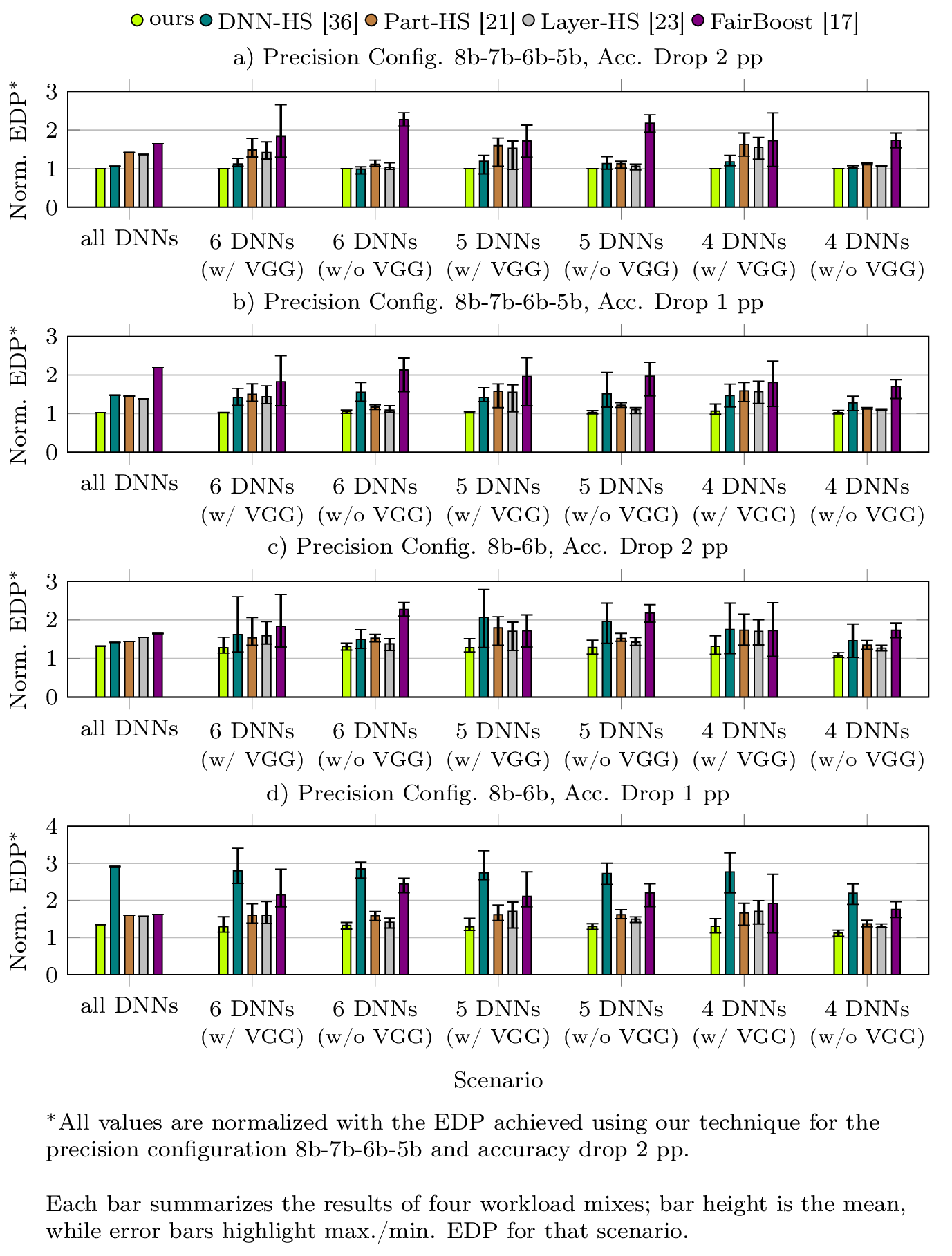}
    \def\captionText{Comparison of our technique with four state-of-the-art techniques under various degrees of concurrency with respect to the normalized EDP. Our technique increases energy efficiency compared to all baselines for all four system configurations evaluated.}
    \caption{\captionText}
    \Description{\captionText}
    \label{fig:results}
\end{figure}

\Cref{fig:results} shows the results of our evaluation.
All results are normalized with respect to the EDP achieved using our technique for the precision configuration 8b-7b-6b-5b and an accepted accuracy drop of two percentage points.
Each bar summarizes the results of four different random workload mixes within each scenario; the bar height is the mean, while the error bars highlight the maximum and minimum EDP for that scenario.
Our approach increases energy efficiency compared to all four baselines (see~\cref{tab:results}).
\begin{table}
    \footnotesize
    \setlength{\tabcolsep}{2pt} % default is 6pt
    \centering
    \caption{Reduction of~\ac{edp} with our work compared to the state of the art.}
    \begin{tabular}{|c|c|c|c|c|c|}
        \hline
        \textbf{\begin{tabular}{c}
             Prec.\\
             Config.
        \end{tabular}} &
        \textbf{\begin{tabular}{c}
             Acc.\\
             Drop
        \end{tabular}} &
        \textbf{\begin{tabular}{c}
             DNN-HS\\
             \cite{spantidi/2023/tetc/hda}
        \end{tabular}} &
        \textbf{\begin{tabular}{c}
             Part-HS\\
             \cite{kress/2023/cn/cnnparted} +\cite{spantidi/2023/tetc/hda}
        \end{tabular}} &
        \textbf{\begin{tabular}{c}
             Layer-HS\\
             \cite{li/2025/iscas/fpga_quant_multi}
        \end{tabular}} &
        \textbf{\begin{tabular}{c}
             FairBoost\\
             \cite{karatzas/2024/tetc/fairboost}
        \end{tabular}} \\
        \hline
        8b-7b-6b-5b & 2 pp & 8\% & 23\% & 19\% & 46\%\\
        \hline
        8b-7b-6b-5b & 1 pp &  26\% & 22\% & 18\% & 43\%\\
        \hline
        8b-6b & 2 pp & 21\% & 19\% & 16\% & 26\% \\
        \hline
        8b-6b & 1 pp & 52\% & 19\% & 16\% & 35\%\\
        \hline
    \end{tabular}
    \label{tab:results}
\end{table}
All~\ac{edp} values are normalized to the~\ac{edp} of our technique for the precision configuration \mbox{8b-7b-6b-5b} and a drop in accuracy of two percentage points.
On average, our technique reduces~\ac{edp} by 26\% and leads to an increase in system utilization of 32\% across all scenarios and comparisons evaluated.

The reduction in \ac{edp} is most pronounced compared to FairBoost, ranging from 26\% to 46\%.
This is because FairBoost follows a depth-first approach, scheduling all layers first for one~\ac{dnn} before moving on to the next.
Therefore, its schedules involve low utilization of the~\ac{hpa}, with an average makespan 63\% longer compared to ours.
Instead, our scheduler at the same time decides the next layer to schedule and where to map it.
Therefore, it can find the best balance between a depth-first and a breadth-first approach.
Compared to \mbox{DNN-HS}, a clear dependence on the configuration of the system can be observed.
The strongest improvement (52\% reduction in~\ac{edp}) is observed for \mbox{8b-6b/1pp}.
This combination leads to the highest contention between concurrently running workloads, which stems from reduced flexibility to schedule to lower precision due to the tighter constraint and fewer sub-accelerators available.
Changing either dimension, using the precision combination 8b-7b-6b-5b or loosening the accuracy constraint to two percentage points, reduces the achievable gains for our technique by the same order of magnitude.
Our scheduler reduces~\ac{edp} by 25\% for the combination 8b-7b-6b-5b/1pp and 21\% for \mbox{8b-6b/2pp}, respectively, with the improvements primarily due to a shorter makespan, while energy is reduced to a lesser degree.
Under the least restrictive configuration, \mbox{8b-7-b-6b-5b/2b} \mbox{DNN-HS} can produce comparable results.
Still, our approach reduces~\ac{edp} by 8\% in this case.
For \mbox{Part-HS} and \mbox{Layer-HS}, the dependence on the system configuration is not as strong.
In fact, opposite to the comparison with \mbox{DNN-HS}, the achievable gains under our technique lessen slightly under a more restrictive system configuration.
Compared to \mbox{Part-HS}, the improvement is 23\% for \mbox{8b-7b-6b-5b/2pp} and 19\% for 8-6/1pp; compared to \mbox{Layer-HS}, it is 19\% and 16\%, respectively.
This indicates that stricter accuracy constraints require fine-grained scheduling decisions at layer level, which both \emph{Layer-HS} and our approach can provide, but only our approach can fully exploit the increased flexibility enabled by our RL-based scheduler.
Moreover, since Layer-HS uses the results of our sensivity analysis as input, all reductions in~\ac{edp} compared to Layer-HS can be exclusively attributed to our RL-based scheduling. 

In general, the number of concurrent~\acp{dnn} does not greatly affect the achievable improvements of our technique over the baselines.
When focusing on workloads that do not involve VGG11/16, a trend becomes apparent: Compared to \mbox{Part-HS} and \mbox{Layer-HS}, the improvements are higher with less concurrency.
\mbox{Layer-HS} performs competitively with our technique with six concurrent~\acp{dnn} not involving VGG11/16.
For all degrees of concurrency and system configurations, our technique reduces~\ac{edp} by 9\% for this specific workload class compared to \mbox{Layer-HS}.
A possible explanation for this observation is that VGG11/16 includes larger convolutional layers (in terms of the computational footprint) compared to other~\acp{dnn} in our benchmark set.
This variation in layer size can lead to a larger slack in the schedules of the heuristic approaches leading to higher makespan and~\ac{edp}.
It indicates that varied multi-\ac{dnn} workloads, in particular, require advanced scheduling solutions.

\section{Conclusion} 
We presented a joint scheduling and quantization framework for multi-\ac{dnn} workloads on \acp{hpa} - the first that holistically considers hardware footprint, inter-DNN trade-offs and quantization sensitivities within a multi-DNN workload.
Our method led to an improvement in energy efficiency of 26\% on average and 52\% at maximum compared to previous state-of-the-art methods, providing resource management optimization for the next generation of intelligent and autonomous embedded systems.

\newpage
\bibliographystyle{ACM-Reference-Format}
\bibliography{bibliography}

\end{document}